\documentclass[11pt]{article}
\usepackage[letterpaper,margin=1in]{geometry}
\usepackage[T1]{fontenc}
\usepackage{lmodern}
\usepackage{microtype}
\usepackage{graphicx}
\usepackage{booktabs}
\usepackage{tabularx}
\usepackage{enumitem}
\usepackage{hyperref}
\usepackage[numbers,sort&compress]{natbib}
\usepackage{caption}
\hypersetup{colorlinks=true,linkcolor=blue,citecolor=blue,urlcolor=blue}
\title{Beyond Brute-Force AutoML: An AI-Driven Autonomous Method for Time-Series Model Discovery}
\author{Kumar Saurabh \and Debapriya Das \and Rahul Kumar Singh \and 
Shanti Swarup Nayak\and  Kumarjit Pathak\\[3pt]
\small Sigmoid Analytics\\
\small \texttt{kumar.s@sigmoidanalytics.com}}
\date{}
\begin{document}
\maketitle
\begin{abstract}

Large language models (LLMs) can support machine-learning research by proposing code changes, running experiments, interpreting results, and selecting subsequent experiments. Recent systems such as autoresearch, FunSearch, and AlphaEvolve illustrate the potential of this iterative approach. Forecasting presents a distinct challenge: its evaluation depends on empirical error over a held-out future window, rather than an exact verifier, and can therefore be affected by leakage or overfitting. We study whether an LLM-driven propose–execute–evaluate loop can be adapted to this setting. The agent modifies a single dataset-agnostic \texttt{predict()} function and retains a change only when it improves a frozen, held-out evaluation harness. On the M5 competition benchmark, the resulting sequence of experiments reduces the seasonal-naive WRMSSE from 0.807 to 0.542 under the official 12-level dollar-weighted metric. During the run, the agent selects a global gradient-boosted model, short autoregressive lags, Tweedie loss, and zero-masking for inactive items. Its largest individual improvement comes from reconstructing the deterministic SNAP calendar signal from information available at the forecast origin, without reading the prohibited calendar table. The experiment journal also records ideas that were tested and rejected, including item-level categorical features, yearly-seasonality lags, and Poisson loss. We describe the system, its experimental trajectory, and the limits of interpreting improvements against a single empirical holdout. The results suggest that autonomous, measurement-gated iteration can be useful for forecasting model discovery, while also highlighting the need for stronger validation across windows and datasets. We release the system as an open-source package.
\end{abstract}

Machine-learning research is often an iterative process. A practitioner proposes a hypothesis, implements a change, runs an experiment, examines the result, and decides what to try next. Repeating this cycle is central to finding a model that performs well enough for deployment. In conventional workflows, the reasoning that connects one experiment to the next is largely supplied by a human. Traditional AutoML systems automate parts of this process by searching predefined model families, pipeline choices, or hyperparameter spaces.

Large language models offer another way to organize experimentation. An LLM-based agent can inspect code, propose a modification, execute it, interpret the measured outcome, and use that evidence to formulate its next hypothesis. In this setup, the model is not simply generating a solution; it is acting as an experimenter within a controlled loop.

Karpathy's autoresearch made this concrete for neural-network training. The system decomposes an experiment into three artifacts: a frozen data-and-evaluation pipeline, a mutable training script, and a natural-language file of research directives. An LLM reads the directives, edits the training script, runs a short experiment, observes the metric, and repeats, keeping changes that help and reverting those that do not. In its original demonstration it ran hundreds of experiments unattended and found a series of training optimizations on its own.

A parallel and older line of work couples an LLM with an explicit evaluator inside an evolutionary search. FunSearch [Romera-Paredes et al., 2024] pairs a pretrained LLM with a systematic evaluator and an island-based population, using the model as a mutation operator over programs; it discovered new constructions for the cap-set problem and improved heuristics for online bin packing. AlphaEvolve [Novikov et al., 2025] generalizes this to the evolution of whole code blocks with richer feedback and reports new results in mathematics and algorithm design, including an improved scheme for 4x4 matrix multiplication. A growing family of systems extends this paradigm [Liu et al., 2024; Sharma, 2025; Shojaee et al., 2025].

These successes share a precondition that is easy to overlook: the evaluator is trustworthy. In theorem proving, a formal verifier mechanically certifies whether a proof is correct. In FunSearch and AlphaEvolve, a deterministic Python evaluator scores each candidate exactly, and a program that scores well genuinely is better on the stated objective. In neural-network training, the loss is a differentiable quantity computed on data the agent may legitimately use. In each case the number the search optimizes cannot be corrupted by the search itself; the objective is exact.

Time-series forecasting has no such verifier. A forecasting model is judged by its empirical error on a held-out window of the future. There is no oracle that certifies a forecast as correct, only a measurement of how far it landed from what happened. That measurement is corruptible. A candidate can lower its held-out error by leaking information from the future into its features, by overfitting the particular held-out window it is scored on, or by exploiting an idiosyncrasy of the metric rather than forecasting better. The objective is empirical, not exact, and this changes what it means for an autonomous search to improve.

This paper asks a direct question: does the autoresearch loop transfer to forecasting, a domain whose evaluator is empirical rather than exact? We adapt the loop to this setting and study its behavior. Our contributions are:

\begin{itemize}[leftmargin=*]
\item  An adaptation of the autoresearch loop to forecasting. We keep Karpathy's three-artifact discipline but replace the training script with a dataset-agnostic \texttt{predict()} contract, so the LLM performs forecasting model selection and feature engineering rather than tuning one fixed network. We pair it with a scale-free per-series judge and a set of anti-leakage constraints stated as hard rules. \end{itemize}

\begin{itemize}[leftmargin=*]
\item  An empirical study on M5. On the M5 competition benchmark, scored with the official 12-level dollar-weighted WRMSSE, the loop lowers a seasonal-naive baseline from 0.807 to 0.542, a 33\% reduction, with no human intervention during the run. We report the full trajectory. \end{itemize}

\begin{itemize}[leftmargin=*]
\item  An analysis of what the loop discovers and rejects. The system independently recovers standard M5 practice and, most strikingly, reconstructs the deterministic SNAP calendar signal in a leakage-safe way, its single largest gain. It also measures and discards ideas that do not help. We treat the system's own feature journal as primary evidence and use it to characterize where the loop reliably improves, where it stalls, and the failure modes that follow from an empirical evaluator. \end{itemize}

We do not claim state of the art on M5, and we do not compete with dedicated AutoML systems or forecasting foundation models. Our object of study is the loop: whether autonomous, LLM-driven, measurement-gated iteration is a workable way to discover forecasting models, and what changes when the objective it optimizes is corruptible.

\section{Background and Related Work}
\subsection{LLM-driven iterative research} The propose, execute, evaluate loop treats the LLM as an experimenter rather than a code generator. Karpathy's autoresearch is the canonical minimal instance: a human writes a directive file and defines the evaluation, and the agent iterates on a single training script, keeping changes that lower a proxy metric. Subsequent work formalizes and extends the pattern, for example by meta-optimizing the search procedure itself or by making the agent's memory of prior experiments more token-efficient [Bilevel Autoresearch, 2026; Stateful ReAct Agents, 2026].

Commentary on the original system also names its limitations candidly: it optimizes an existing pipeline rather than inventing new architectures, it benefits from a well-chosen directive file that itself requires expertise, and it needs guardrails against overfitting the proxy metric. These limitations motivate our study, because they are sharper in forecasting than in the LLM-training setting where the loop was first shown.

\subsection{LLM-guided program search with an evaluator} FunSearch [Romera-Paredes et al., 2024] established that a pretrained LLM, used as a mutation operator inside an evolutionary loop with a systematic evaluator, can discover programs that surpass known results on open problems. It maintains a population of scored programs across islands, samples high-scoring programs as few-shot context, and asks the LLM to produce better ones. AlphaEvolve [Novikov et al., 2025] generalizes the mutable unit from a single function to arbitrary code blocks and strengthens the feedback, reporting advances across mathematics and systems. A large and active literature builds on both [Liu et al., 2024; Sharma, 2025; Shojaee et al., 2025]. The defining feature of this line, for our purposes, is the evaluator: it is exact. FunSearch can certify that a candidate cap set is valid and measure exactly how large it is. The search cannot cheat the objective.

\subsection{Automated and learned forecasting} Automated forecasting has a long history, spanning classical statistical model selection, automated pipeline construction, and contemporary forecasting models trained across multiple series. Reviews of automated time-series forecasting describe automation across preprocessing, feature engineering, hyperparameter optimization, method selection, and ensembling [10, 11]. The present work differs from conventional AutoML in its search mechanism: rather than selecting only among a predefined collection of models or configurations, the LLM proposes changes to the forecasting implementation itself. This distinction does not imply that the approach replaces established AutoML methods; it defines a complementary experimental paradigm whose effectiveness must be evaluated empirically.

\subsection{The gap this paper addresses} The successes of Section 2.2 rest on exact evaluators, and the loop of Section 2.1 was demonstrated on a differentiable training objective the agent may legitimately compute. Forecasting sits outside both conditions. Its objective is an empirical measurement on a held-out future, and that measurement can be improved in ways that do not correspond to better forecasting: through leakage, through overfitting the scored window, or through metric-specific exploits. This paper studies whether the loop still works under this weaker guarantee, what disciplines are needed to keep its results meaningful, and what its behavior reveals about the difference between an exact and an empirical objective.

\section{Method: Autoresearch for Forecasting}
\subsection{Three artifacts} We retain the three-artifact structure that makes the autoresearch loop reproducible and keeps the agent's editable surface small.

\paragraph{The directives (program.md)} A natural-language rulebook that the agent reads but never edits. It states the goal (drive validation WRMSSE down), the loop, the hard constraints, and a discipline of discovery: start from a dumb baseline, do not jump to a known recipe, try the cheapest idea that could move the metric first, and keep a change only if it lowers the measured score. It also instructs the agent to let the per-level error breakdown, not intuition, choose the next target, and to maintain a running feature journal.

\paragraph{The mutable solution (solution.py)} The single file the agent edits. Everything inside is open to it: features, model family, target transform, loss, granularity, and post-processing. The one fixed element is the function signature.

\paragraph{The frozen judge and runner (eval\_harness.py, run.py)} The evaluation pipeline and the experiment driver, which the agent may not modify. The runner loads the panel, hides the holdout, calls the agent's \texttt{predict()} on train-only history, scores the forecast, prints the result, and appends it to a log. The judge is described in Section 3.3. This maps directly onto Karpathy's prepare, train, program decomposition, with one deliberate substitution described next.

The \texttt{predict()} contract: model selection, not hyperparameter tuning In the original autoresearch the mutable artifact is a training script for one model, so the agent's moves are largely hyperparameters and architecture tweaks to that model. We replace it with a forecasting contract: the forecasting contract is expressed as \texttt{predict(...)}. The surrounding text defines train-only history as input and forecasts for each series over the horizon as output.

train\_panel is a long table of train-only history; series\_ids fixes the output row order; the function returns a forecast for each series over the horizon. Nothing constrains how the forecast is produced. The agent may fit one global model across all series, a model per group, a hybrid, or a statistical rule as a fallback. This shifts the search from tuning a fixed model to choosing and engineering the model itself, which is the natural unit of a forecasting decision. It also makes the same harness dataset-agnostic: any long panel of (series, time, target) can be dropped in behind the same contract.

\subsection{A scale-free, corruption-resistant judge} The judge scores a forecast on a held-out window and is designed so that the number it returns is hard to improve without genuinely forecasting better. It has three properties.

\paragraph{Held-out by construction} The last horizon periods of each series are removed before the panel is handed to \texttt{predict()}. The agent's function sees only train history; the actuals it is scored against are never in scope. The directives reinforce this as a hard rule, and the runner enforces the train cutoff.

\paragraph{Scale-free per series} We score with the official M5 metric, WRMSSE, computed over all twelve aggregation levels and weighted by each series' share of dollar sales in the last 28 training days. Per-series RMSSE divides squared forecast error by the mean squared one-step difference over the series' active history, so a high-volume item and a low-volume item contribute comparably and the metric is not dominated by scale. As a correctness anchor, a naive repeat-last forecast must reproduce the known WRMSSE of 1.118 on the real data; if it does not, the harness is mis-built.

\paragraph{Leakage-resistant by rule} Because the objective is empirical, the judge alone cannot prevent a candidate from cheating it. We therefore state anti-leakage constraints as hard rules the agent must follow: use only the passed train\_panel, never any day beyond the train cutoff; construct all lag and rolling features shift-then-roll so no row sees its own or a future value; and when forecasting recursively, feed the model its own predictions rather than real future values. These rules are the forecasting analogue of the exact verifier the other paradigms enjoy for free.

They do not make the objective exact, but they remove the most common ways an empirical objective can be corrupted.

\subsection{The loop} Each iteration proceeds as in the original autoresearch:

\noindent\textbullet{} Read the log; find the best score so far and its per-level breakdown.\par

\noindent\textbullet{} Read the current solution.py.\par

\noindent\textbullet{} Form one hypothesis aimed at the weakest level; make one small, reviewable change.\par

\noindent\textbullet{} Run the experiment; read the printed WRMSSE. 5. If lower than the best, keep the change and note why it worked; if not, revert to the best snapshot and try a different idea.

\noindent\textbullet{} Repeat. The agent runs unattended, deciding for itself what to try next. It stops when a fixed number of consecutive experiments fail to beat the best, or when the score crosses a target floor. Throughout, it maintains a feature journal: one line per idea, marked KEPT or DROPPED, with the measured score and a short reason. The journal is both a memory that prevents repeated dead ends and, for us, the primary record of what the search discovered.

\subsection{Discovery discipline} Two directives are worth isolating because they shape what the results mean. First, discover, do not assume: the agent is told to begin from the dumb baseline and reach every conclusion by measurement on this data, rather than importing a known winning recipe from memory or the web. Second, one change at a time: each experiment tests a single hypothesis, so that an improvement or regression can be attributed to a specific cause and logged as such. Together these turn the run into an auditable sequence of measured decisions rather than a single leap to an answer.

\section{Experimental Setup}
\paragraph{Dataset.} The M5 competition dataset: unit sales of 3,049 products across 10 Walmart stores in three US states, at daily resolution, comprising roughly 30,000 bottom-level series and about 58 million rows in long form. We score at all twelve M5 aggregation levels.

\paragraph{Metric} The official M5 WRMSSE, as described in Section 3.3. Lower is better. The seasonal-naive starting solution scores 0.807; the repeat-last anchor is 1.118.

\paragraph{Baseline} The run begins from a seasonal-naive solution.py, which the directives require the first iteration to replace with a trained model.

\paragraph{Budget and control} A single unattended run. The agent proposes, executes, and evaluates each candidate itself; no human intervenes during the run. We report the ML lineage of the run, which comprises 31 scored candidates.

\paragraph{Model and environment} The agent is an LLM driving the loop through a command-line runner. Experiments run on a single commodity machine; the directives include a memory discipline (work per group, downcast, release memory between groups) because the full panel does not fit in memory at once, a constraint we return to in the analysis.

\section{Results}
\subsection{Trajectory} Table 1 shows the sequence of kept improvements, each the new best at the time it was measured.

\begin{table}[htbp]
\centering
\caption{Kept-improvement lineage on M5 (WRMSSE on test set; lower is better).}
\label{tab:trajectory}
\begin{tabularx}{\linewidth}{@{}l r X@{}}
\toprule
Milestone & WRMSSE & What changed \\
\midrule
Seasonal-naive baseline & 0.807 & Starting solution \\
First gradient-boosted model & 0.648 & Store-level LightGBM on short lags and lagged rolling means \\
Global model & 0.616 & One model across all stores on the last 365 days \\
Global with multiplier & 0.614 & Post-hoc 1.03 scaling to correct a low bias \\
Zero-masking & 0.613 & Force zero for items with no sales in the prior 28 days \\
High-capacity global & 0.608 & Larger trees and more rounds to use the full panel \\
SNAP calendar features & 0.553 & Leakage-safe reconstruction of the SNAP schedule \\
Weekend correction & 0.542 & Targeted multiplier on high-traffic weekend days \\
\bottomrule
\end{tabularx}
\end{table}
\begin{figure}[htbp]
\centering
\includegraphics[width=0.94\linewidth]{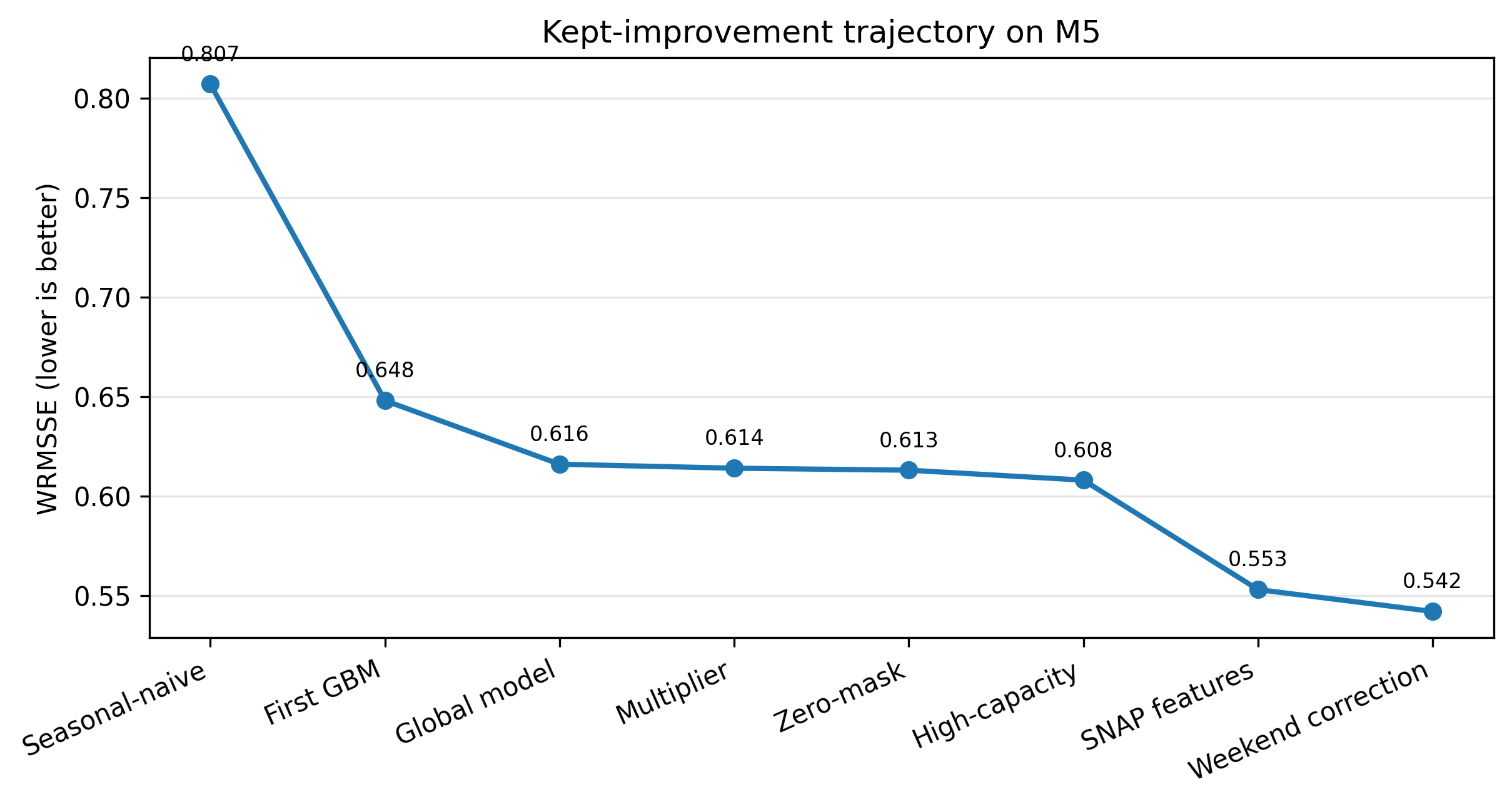}
\caption{WRMSSE across the kept-improvement lineage.}
\label{fig:trajectory}
\end{figure}

seasonal-naive baseline 0.807 starting solution

first gradient-boosted model 0.648 store-level LightGBM on short lags and lagged rolling means

global model 0.616 one model across all stores on the last 365 days

global with multiplier 0.614 post-hoc 1.03 scaling to correct a low bias

zero-masking 0.613 force zero for items with no sales in the prior 28 days

high-capacity global 0.608 larger trees and more rounds to use the full panel

SNAP calendar features 0.553 leakage-safe reconstruction of the SNAP schedule

weekend correction 0.542 targeted multiplier on high-traffic weekend days

The loop reduces error from 0.807 to 0.542, a 33\% improvement, over the course of the run. The descent is not smooth in the raw log: of the 31 scored candidates, many regressed and were reverted. What Table 1 records is the kept lineage, the subset of ideas that survived measurement.

\subsection{What the loop discovered} The kept lineage recovers, from a dumb baseline and without being told, much of what is known to work on M5.

\paragraph{A global model over the full panel} The single largest structural decision was to move from per-store models to one global gradient-boosted model trained across all stores on recent history (0.648 to 0.616). The agent's own note attributes the gain to cross-learning of signals across stores, which is precisely why global models dominate M5 leaderboards.

\paragraph{Short lags and lagged rolling means} The agent converged on a compact feature set: lags at 28, 35, and 56 days, and rolling means of the 28-day lag. It explicitly tested and rejected longer and denser alternatives, settling on the simplest set that generalized.

\paragraph{Tweedie loss with a bias correction} It selected a Tweedie objective for the sparse, count-like sales, then observed that Tweedie systematically under-forecasts high-variance peaks and corrected this with post-hoc multipliers, a general 1.03 scaling and an additional targeted lift on weekends.

\paragraph{Zero-masking of inactive items} Items with no sales in the prior 28 days were forced to a prediction of exactly zero, removing residual noise from discontinued products.

\paragraph{Leakage-safe SNAP reconstruction} The single largest gain in the entire run (0.613 to 0.553) came from reconstructing the SNAP food-assistance calendar. SNAP disbursement days drive large mid-month demand spikes in the M5 data, but the calendar is an external table the prediction function is not permitted to read. The agent derived the SNAP schedule from the forecast origin itself, using the deterministic day-of-month structure of the program to reconstruct the signal without reading prohibited data. This is notable on two counts. It is the kind of domain insight one expects from an experienced competitor, arrived at autonomously. And it was achieved within the leakage constraints rather than by circumventing them, which is exactly the behavior the discipline of Section 3.3 is meant to produce.

\subsection{What the loop rejected} A search that only reports its wins is not auditable. The feature journal records fifteen ideas that were measured and dropped, each with the score that killed it. Several are instructive:

\begin{itemize}[leftmargin=*]
\item  Item-level categorical features. Adding item\_id as a categorical repeatedly raised error (for example 0.616 to 0.638), because the tree model memorized item idiosyncrasies rather than relying on recent dynamics. The agent concluded, correctly, that item identity hurts generalization here. \end{itemize}

\begin{itemize}[leftmargin=*]
\item  Yearly seasonality. Lag-364 and year-over-year rolling features raised error (to 0.645), because the global model was trained on a limited window and yearly signals both reduced usable history and introduced non-stationarity. \end{itemize}

\begin{itemize}[leftmargin=*]
\item  Poisson loss. Poisson regression scored worse than Tweedie (0.650), and the agent kept Tweedie.
\end{itemize}

\begin{itemize}[leftmargin=*]
\item  Peak-detection and dense-lag features. Rolling max features and contiguous lags 29 through 34 added noise without benefit and were dropped.
\end{itemize}

In each case the decision was made on a measured number, not on prior belief, and logged with a reason. This is the property the discovery discipline is designed to enforce, and it is what distinguishes an autonomous search from a single generated solution.

\section{Analysis and Limitations}
\subsection{The loop transfers, under discipline} The headline finding is simply that the loop works in this setting: an unattended, LLM-driven, measurement-gated search reduced M5 WRMSSE by a third from a dumb baseline and, along the way, rediscovered standard practice and one genuinely competition-grade insight. This is not obvious a priori. Forecasting lacks the exact evaluator that underwrites FunSearch and proof search, and the original autoresearch was demonstrated on a differentiable objective the agent could freely compute. That the loop still produces a coherent, auditable ascent under an empirical objective is the paper's central positive result.

\subsection{The evaluator is empirical, and that is the fragile part} The same property that makes forecasting interesting makes its results delicate. Because the objective is a measurement rather than a proof, the number went down and the model got better are not the same statement.

Three failure modes follow directly. A candidate can lower held-out error by leaking future information into a feature. It can lower error on the specific window it is scored on while generalizing worse, overfitting the holdout.

And it can exploit a quirk of the metric rather than forecasting better. Our anti-leakage rules and held-out-by-construction judge close the most direct of these routes, and the SNAP episode shows the discipline working as intended. But rules stated in a directive file are enforced by the agent's compliance, not by a verifier that rejects a leaking program outright. A single held-out window cannot, by itself, distinguish a genuine improvement from one that overfits it. The gap between an empirical objective and an exact one is therefore not fully closed by the disciplines here; it is narrowed. Characterizing and closing that gap is the natural next problem.

\subsection{The creativity ceiling} Consistent with observations about the original autoresearch, the loop excels at methodical improvement within a familiar space and does not invent fundamentally new methods. Its moves are recognizable to any forecasting practitioner: global versus local, which lags, which loss, which post-processing. The SNAP reconstruction is the most creative step, and even it is the application of domain knowledge rather than a new algorithm. For the large fraction of applied forecasting that is careful iteration rather than invention, this ceiling is not a barrier; for genuine novelty, a human is still required.

\subsection{Single track and single dataset} Two limitations bound our claims. First, the loop is single-track: it improves one solution along one path and has no population or diversity mechanism, so a promising direction abandoned early is not revisited. Second, our study is on a single dataset. M5 is the standard benchmark and its authoritative metric makes the result credible, but a single benchmark cannot establish that the loop generalizes across forecasting domains. Broader evaluation across datasets with different frequencies, horizons, and covariate structures is needed to make that claim, and we leave it to future work.

\subsection{Compute and memory} The run is CPU-feasible, unlike the GPU-bound original, which is an advantage for accessibility. It is nonetheless bounded by memory: the full M5 panel does not fit at once, and the directives encode a per-group discipline to stay within a commodity machine. Larger panels or richer feature sets press against this limit, and part of the agent's effort goes to staying inside it rather than to modeling.

\section{Conclusion}
We adapted the autoresearch loop, previously demonstrated for neural-network training and, in its evolutionary cousins, for exact program search, to time-series forecasting, a domain whose evaluator is empirical rather than exact. Keeping the three-artifact discipline but substituting a dataset-agnostic \texttt{predict()} contract and a scale-free held-out judge with explicit anti-leakage rules, we ran the loop unattended on the M5 benchmark. It lowered the official WRMSSE from a seasonal-naive 0.807 to 0.542, a 33\% improvement, and did so by an auditable sequence of measured decisions: it built a global gradient-boosted model, chose a compact and well-justified feature set, corrected a loss-induced bias, masked inactive items, and reconstructed the SNAP calendar in a leakage-safe way for its largest single gain, while measuring and rejecting fifteen ideas that did not help. The loop transfers, and it produces a legible research trail rather than an opaque answer. It also exposes the price of an empirical objective: the disciplines that keep the search honest are rules the agent follows, not a verifier that cannot be fooled, and a single held-out window cannot certify that a kept improvement will generalize. We release the system as an open-source package so that others can reproduce these runs and extend them to further datasets.

\section*{References}
[1] A. Novikov et al., “AlphaEvolve: A coding agent for scientific and algorithmic discovery,” Google DeepMind, 2025.

[2] B. Romera-Paredes et al., “Mathematical discoveries from program search with large language models,” Nature, vol. 625, pp. 468–475, 2024.

[3] F. Liu et al., “Evolution of Heuristics: Towards efficient automatic algorithm design using large language models,” 2024.

[4] A. Sharma, “OpenEvolve: An open-source evolutionary coding agent,” 2025.

[5] P. Shojaee, K. Meidani, S. Gupta, A. Barati Farimani, and C. K. Reddy, “LLM-SR: Scientific equation discovery via programming with large language models,” ICLR, 2025.

[6] A. Karpathy, “autoresearch,” software repository, 2026. https://github.com/karpathy/autoresearch

[7] “Bilevel Autoresearch: Meta-Autoresearching Itself,” arXiv:2603.23420, 2026.

[8] “Remember, Don’t Re-read: Stateful ReAct Agents for Token-Efficient Autonomous Experimentation,” arXiv:2606.14945, 2026.

[9] A. Géron, “Autoresearch,” project reference as cited in the submitted manuscript. (Verify intended citation details before submission.)

[10] S. Meisenbacher, M. Turowski, K. Phipps, M. Rätz, D. Müller, V. Hagenmeyer, and R. Mikut, “Review of automated time series forecasting pipelines,” Wiley Interdisciplinary Reviews: Data Mining and Knowledge Discovery, vol. 12, no. 6, e1475, 2022. doi:10.1002/widm.1475.

[11] “Review of ML and AutoML Solutions to Forecast Time-Series Data,” Archives of Computational Methods in Engineering, vol. 29, pp. 5297–5311, 2022. doi:10.1007/s11831-022-09765-0.

[12] S. Makridakis, E. Spiliotis, and V. Assimakopoulos, “The M5 competition: Background, organization, and implementation,” International Journal of Forecasting, vol. 38, no. 4, pp. 1325–1336, 2022. doi:10.1016/j.ijforecast.2021.07.007.

[13] S. Makridakis, E. Spiliotis, and V. Assimakopoulos, “M5 accuracy competition: Results, findings, and conclusions,” International Journal of Forecasting, vol. 38, no. 4, pp. 1346–1364, 2022. doi:10.1016/j.ijforecast.2021.11.013.

[14] S. Makridakis, E. Spiliotis, and V. Assimakopoulos, “Predicting/hypothesizing the findings of the M5 competition,” International Journal of Forecasting, vol. 38, no. 4, pp. 1337–1345, 2022. doi:10.1016/j.ijforecast.2021.09.014. [15] R. J. Hyndman and A. B. Koehler, “Another look at measures of forecast accuracy,” International Journal of Forecasting, vol. 22, no. 4, pp. 679–688, 2006. doi:10.1016/j.ijforecast.2006.03.001.

\end{document}